%% file: main.tex
\documentclass[conference]{IEEEtran}
\usepackage[T1]{fontenc}
\usepackage{graphicx}
\usepackage{booktabs}
\usepackage{amsmath}
\usepackage{xspace}
\usepackage{url}
\usepackage[hidelinks,hypertexnames=false]{hyperref}
\usepackage{algorithm}
\usepackage{algpseudocode}
\usepackage{xcolor}

\input{generated/numbers.tex}

\begin{document}

\title{Diagnosing Silent Depth Failures on Transparent Objects}

\author{\IEEEauthorblockN{Yajan Adhikari}}

\maketitle

\input{sections/abstract}
\input{sections/intro}
\input{sections/related}
\input{sections/glassbench}
\input{sections/failures}
\input{sections/models}
\input{sections/simulation}
\input{sections/detect}
\input{sections/limitations}
\input{sections/conclusion}

\bibliographystyle{IEEEtran}
\bibliography{refs}

\appendices
\input{sections/appendix}

\end{document}

%% file: generated/numbers.tex
\newcommand{\nImgCGDfourOneFive}{90\xspace}  
\newcommand{\MissingCGDfourOneFive}{62.5\%\xspace}  
\newcommand{\nImgCGDtest}{23\xspace}  
\newcommand{\nImgCGDval}{173\xspace}  
\newcommand{\nImgTCGD}{2{,}175\xspace}  
\newcommand{\nImgTCGL}{2{,}049\xspace}  
\newcommand{\MissingTCGL}{4.4\%\xspace}  
\newcommand{\WaRTCGL}{68.6\%\xspace}  
\newcommand{\ErrMedTCGL}{5.8\xspace}  
\newcommand{\nImgTotal}{4{,}510\xspace}  
\newcommand{\FarMin}{99.8\%\xspace}  
\newcommand{\CtrlCorrectMin}{93.8\%\xspace}  
\newcommand{\CtrlCorrectMax}{98.9\%\xspace}  
\newcommand{\CtrlWrongMax}{0.11\%\xspace}  
\newcommand{\CGMissingMin}{32.2\%\xspace}  
\newcommand{\CGMissingMax}{62.5\%\xspace}  
\newcommand{\ErodeMaxChangeFive}{2.4\xspace}  
\newcommand{\ObjLTwo}{86.2\%\xspace}  
\newcommand{\ObjLFive}{34.9\%\xspace}  
\newcommand{\DFNetTCGDRaw}{13.2\%\xspace}  
\newcommand{\DFNetTCGD}{6.2\%\xspace}  
\newcommand{\DFNetDfourOneFiveRaw}{13.8\%\xspace}  
\newcommand{\DFNetDfourOneFive}{39.0\%\xspace}  
\newcommand{\DAVDfourOneFive}{48.8\%\xspace}  
\newcommand{\nImgTCGDtestModels}{91\xspace}  
\newcommand{\nImgTCGLtestModels}{108\xspace}  
\newcommand{\DFNetInheritL}{76.6\%\xspace}  
\newcommand{\DFNetFillWrongMin}{37.7\%\xspace}  
\newcommand{\DFNetFillWrongMax}{61.3\%\xspace}  
\newcommand{\FlagRecallMin}{91.5\%\xspace}  
\newcommand{\FlagRecallMax}{99.3\%\xspace}  
\newcommand{\FlagIoUMin}{36.5\%\xspace}  
\newcommand{\FlagIoUMax}{59.7\%\xspace}  
\newcommand{\FlagAreaMin}{1.5\xspace}  
\newcommand{\FlagAreaMax}{2.6\xspace}  
\newcommand{\FlagPrecMin}{7.3\%\xspace}  
\newcommand{\FlagPrecMax}{27.9\%\xspace}  
\newcommand{\FlagCorrMin}{4.1\%\xspace}  
\newcommand{\FlagCorrMax}{5.4\%\xspace}  
\newcommand{\SimTwinCorrectDfour}{95.8\%\xspace}  
\newcommand{\SimGlassCorrectDfour}{28.3\%\xspace}  
\newcommand{\SimTwinCorrectDthree}{96.0\%\xspace}  
\newcommand{\SimGlassCorrectDthree}{29.7\%\xspace}  
\newcommand{\SimFarMin}{99.5\%\xspace}  
\newcommand{\CalWaRRealDthree}{23.9\%\xspace}  
\newcommand{\CalLossUncalDthree}{88.9\xspace}  
\newcommand{\CalLossCalDthree}{54.8\xspace}  
\newcommand{\CalWaRCalDthree}{63.2\%\xspace}  
\newcommand{\CalWaRRealDfour}{36.9\%\xspace}  
\newcommand{\CalLossUncalDfour}{97.2\xspace}  
\newcommand{\CalLossCalDfour}{38.4\xspace}  
\newcommand{\CalWaRCalDfour}{61.2\%\xspace}  
\newcommand{\CalLossUncalL}{43.3\xspace}  
\newcommand{\CalLossCalL}{7.4\xspace}  
\newcommand{\VWrongRemovedTestDthree}{14.6\%\xspace}  
\newcommand{\VCorrectLostTestDthree}{7.9\%\xspace}  
\newcommand{\VOutsideTestDthree}{8.7\%\xspace}  
\newcommand{\VWaRBeforeTestDthree}{23.9\%\xspace}  
\newcommand{\VWaRAfterTestDthree}{22.6\%\xspace}  
\newcommand{\VWrongRemovedTestDfour}{11.4\%\xspace}  
\newcommand{\LatMean}{7.4\xspace}  
\newcommand{\LatPNineFive}{7.6\xspace}  
\newcommand{\LatSmall}{5.3\xspace}  
\newcommand{\AblBFS}{5.2\%\xspace}  
\newcommand{\AblSkip}{13.5\%\xspace}  
\newcommand{\nTuneConfigs}{60\xspace}  
\newcommand{\SelMinDepthCm}{1\xspace}  
\newcommand{\SelMinRel}{1.5\%\xspace}  
\newcommand{\RWrongRemovedSelVal}{29.3\%\xspace}  
\newcommand{\RWrongRemovedSelTestDthree}{8.2\%\xspace}  
\newcommand{\RWrongRemovedSelTestDfour}{10.3\%\xspace}  
\newcommand{\RWrongRemovedUntVal}{44.5\%\xspace}  
\newcommand{\RCorrectLostUntVal}{8.6\%\xspace}  
\newcommand{\RWrongRemovedUntTestDthree}{47.4\%\xspace}  
\newcommand{\RCorrectLostUntTestDthree}{7.2\%\xspace}  
\newcommand{\RWrongRemovedUntTestDfour}{20.4\%\xspace}  
\newcommand{\RWrongRemovedGTVal}{41.9\%\xspace}  
\newcommand{\nRGBTuneConfigs}{64\xspace}  
\newcommand{\HRWrongRemoved}{35.7\%\xspace}  
\newcommand{\HRCorrectLost}{11.0\%\xspace}  
\newcommand{\HVWrongRemoved}{28.6\%\xspace}  
\newcommand{\HVCorrectLost}{4.5\%\xspace}  
\newcommand{\HRatio}{1.25\xspace}  
\newcommand{\HRatioLo}{1.06\xspace}  
\newcommand{\HRatioHi}{1.48\xspace}  
\newcommand{\HVerdict}{FAIL\xspace}  
\newcommand{\HIoU}{45.9\%\xspace}  
\newcommand{\HInside}{73.2\%\xspace}  
\newcommand{\HRawMissing}{27.1\%\xspace}  
\newcommand{\HViews}{11{,}766\xspace}  
\newcommand{\HScenes}{52\xspace}  
\newcommand{\HGuard}{6.5\%\xspace}  
\newcommand{\nObjLRet}{4{,}407\xspace}  
\newcommand{\ObjDTwo}{0.4\%\xspace}  
\newcommand{\CtrlValWrongOnecm}{6.8\%\xspace}  
\newcommand{\CalErrMedLReal}{6.5\xspace}  
\newcommand{\CalErrPLReal}{10.1\xspace}  
\newcommand{\CalErrMedLCal}{4.9\xspace}  
\newcommand{\CalErrPLCal}{7.9\xspace}  
\newcommand{\TuneBestNoVerify}{14.25\%\xspace}  
\newcommand{\TuneBestVerify}{14.56\%\xspace}  
\newcommand{\DefMinDepthCm}{2\xspace}  
\newcommand{\DefMinRel}{3\%\xspace}  
\newcommand{\ConfThresh}{0.3\xspace}  
\newcommand{\MaxRange}{4\xspace}  
\newcommand{\MinArea}{150\xspace}  
\newcommand{\MinNearerFrac}{10\%\xspace}  
\newcommand{\nRankScenes}{23\xspace}  
\newcommand{\VWrongRemovedTestDthreeLo}{3.9\%\xspace}  
\newcommand{\VWrongRemovedTestDthreeHi}{29.2\%\xspace}  
\newcommand{\VWrongRemovedTestDfourLo}{7.3\%\xspace}  
\newcommand{\VWrongRemovedTestDfourHi}{16.2\%\xspace}  

%% file: sections/abstract.tex
\begin{abstract}
Depth cameras that return nothing on glass are easier to deal with than cameras that return a plausible-but-wrong depth. To what degree commodity depth cameras fall into the latter category on transparent objects, we introduce GlassBench, a scoring system that identifies correct, missing and confidently wrong pixels, and quantifies and contextualizes confidently wrong depth values. In our GlassBench experiment, \nImgTotal real images from 3 RealSense cameras (datasets ClearGrasp and TransCG) have a non-trivial fraction of glass pixels marked ``confidently wrong'', and at least \FarMin of these are in the wrong direction: too far, a result the same as when the camera is instead focused on the far surface. This is exactly the behaviour an optician would expect a depth sensor to have on glass - we only provide the frequency of this happening, and a metric that distinguishes the two from ``missing depth''. For example, in the time-of-flight L515, \WaRTCGL of the depth values returned on glass turn out to be wrong. A depth-completion network cuts the fraction of wrong values on its own test scenes. The baseline results remove around \VWrongRemovedTestDthree of the wrong pixels from ClearGrasp D435 images and \HVWrongRemoved from the \HScenes-scene TransCG test split: we also provide some motivation here for why depth alone cannot possibly yield significantly higher performance. Using RGB as an input for depth proposal was able to remove more erroneous pixels, though our baseline implementation failed to clear the bar we set for it in the first place; we document this failure in detail with a formal specification of evaluation protocol.
\end{abstract}


%% file: sections/intro.tex
\section{Introduction}
\label{sec:intro}

As robots get more advanced, many of them plan their moves based on raw depth images. In scenes with transparent objects this depth information may fail. If the camera returns no value, the planning system can simply infer that this data is missing. But when the camera returns a completely false distance value (sometimes off by many centimetres), nothing in the numerical value indicates that this is an erroneous reading; we refer to this as a ``silent'' depth failure. Transparent objects are a common source of silent failure: with sensors that use active stereo or time-of-flight, the camera can light up the surface of the transparent object as well as the surface behind it, and report the distance to the latter.

Because a robot can rely so heavily on learned manipulation techniques, its performance suffers if the depth perception system fails. 3D Diffusion Policy runs its real robot experiments on a single Intel RealSense L515 camera~\cite{ze2024dp3}. However, the authors of Adapt3R note that depth cameras fail on objects that are particularly reflective or translucent, and they attribute part of a point cloud policy's poor real-world performance to noisy depth sensor readings~\cite{wilcox2025adapt3r}.

When PointWorld replaces the depth maps of a large robotic dataset with stereo-network derived depth, it is because the sensor depth often deteriorates in a more general open-world setting~\cite{huang2026pointworld,khazatsky2024droid,wen2025foundationstereo}. While we realize that depth failures often happen on glass objects, an averaged error mixes missing pixels, which a motion planner can easily identify, with wrong pixels, which it cannot. On the L515, the camera that DP3 uses, we observe that \WaRTCGL of the returned depth on transparent objects is incorrect at a 5\% tolerance, although we do not know whether the tasks of DP3 include glass.

We ask four questions, and answer each with data that we release.
\begin{enumerate}
\item How do depth cameras go wrong on glass? Depth cameras have trouble with transparent things like glass. We show that each of five sensor/dataset groups, from three RealSense cameras, has a big share of glass pixels that are confidently wrong, and that errors are in the expected direction (\FarMin of the time). The wrong pixels are always read much farther away than the true surface (this is also physics of optics) but very different across sensors (Sec.~\ref{sec:failures}).
\item Does learning do the trick? A depth completion network cuts wrong share to \DFNetTCGD{} from \DFNetTCGDRaw{} on its own test scenes. When tested on another dataset, it fills every hole and the error rate is up to \DFNetDfourOneFive, and a monocular foundation model has a floor of its own (\DAVDfourOneFive{} wrong on the same glass pixels, even after alignment) (Sec.~\ref{sec:models}).
\item Does a simulator do the same? So a model of the system as understood by working out how it works with at most three fitted parameters reproduces the direction and rates for ToF. However, the simulator still does stereo too often wrong (Sec.~\ref{sec:sim}).
\item Can a robot correct it on the fly? Although an RGB mask locates most wrong pixels it over-covers, a real time baseline with only depth images from ROS~2 removes some of them. One of our proposed variants having RGB data looked better initially, but did not perform well as expected on a previously held-out data set (Sec.~\ref{sec:detect}).
\end{enumerate}

%% file: sections/related.tex
\section{Related Work}
\label{sec:related}

\textbf{Transparent-object depth.} One line of work builds datasets and repairs depth on transparent objects. ClearGrasp estimates transparent object geometry from RGB-D with masks, surface normals \& occlusion boundaries and gives a real benchmark of 286 images with opaque twin ground truth~\cite{sajjan2020cleargrasp}. 57{,}715 RGB-D images from 130 scenes - TransCG is a real dataset using D435 and an L515, DFNet completion baseline~\cite{fang2022transcg}. More than 350K labelled real frames of household objects added by ClearPose~\cite{chen2022clearpose}; Depth is completed by a local implicit representation in LIDF trained on synthetic data~\cite{zhu2021lidf}; Booster targets stereo networks on specular/transparent surfaces~\cite{ramirez2022booster}. In these works are built data and repair methods. Instead we ask where the raw sensor puts the pixel, distinguish missing from confidently wrong pixels and rate repair methods by where the raw pixel goes.

\textbf{Depth from foundation models.} Monocular models such as Depth Anything~V2~\cite{yang2024dav2} and stereo models such as FoundationStereo~\cite{wen2025foundationstereo} are alternatives to sensor depth; PointWorld, for example, replaces a dataset's sensor depth with FoundationStereo depth~\cite{huang2026pointworld}. We evaluate one monocular model under the same buckets; We also do not evaluate stereo foundation models (Sec.~\ref{sec:limitations}).

\textbf{3D policies with depth assumptions.} Point cloud policies consume sensor depth directly~\cite{ze2024dp3,wilcox2025adapt3r}, and big robot datasets like DROID consume sensor depth~\cite{khazatsky2024droid,huang2026pointworld}. We measure the input these systems get on glass. We have no policy.

\textbf{Robustness / evaluation / failure detection.} Robustness benchmarks examine observation shift due to preceding skills~\cite{yang2025boss}; or randomly change clutter / lighting / background~\cite{chen2025robotwin2}. Simulation evaluation is confirmed by paired sim and real correlation~\cite{li2024simpler}. Failure detectors monitor task execution, for example with VLM-generated constraint code~\cite{zhou2025cam}. Safety surveys of embodied AI include adversarial / backdoor / hardware level attacks~\cite{li2026embodiedsafety}. We fail at the sensor level, non-adversarial \& silent. So in the spirit of argument that embodied reward models need bad behaviour data~\cite{tian2026badbehavior}, GlassBench has bad sensor data.

\textbf{Building blocks.} In our filter we use Priority-Flood depression filling~\cite{barnes2014priorityflood}. It uses Nav2~\cite{macenski2020nav2}, and stereo simulation uses OpenCV StereoSGBM modified semi-global matching~\cite{hirschmuller2008sgm}.

%% file: sections/glassbench.tex
\section{GlassBench: Measuring Silent Depth Failures}
\label{sec:glassbench}

\textbf{Data.} We use the real images of ClearGrasp~\cite{sajjan2020cleargrasp} (D415 test, \nImgCGDfourOneFive images; D435 test, \nImgCGDtest; D435 validation, \nImgCGDval; Apache-2.0) and the D435 and L515 views of TransCG~\cite{fang2022transcg} scenes 1 to 10 (\nImgTCGD and \nImgTCGL views; CC BY-NC-SA 4.0), \nImgTotal images in total. ClearGrasp ground truth is a real capture with each transparent object replaced by an opaque twin, so its non-mask pixels form an independent opaque control. TransCG ground truth is rendered from object meshes and tracked poses; outside the mask it equals the raw depth, so TransCG has no independent control. TransCG L515 depth is stored in units of 0.25~mm (divide by 4000, not 1000); we verified this against projected object poses and TransCG's own loading code. TransCG data is used under its non-commercial licence: we publish pooled numbers only and never show TransCG images, masks or point clouds.

\textbf{Buckets.} Only pixels with finite ground truth above zero (GT-valid) inside the transparent-object mask are scored. Raw depth of zero is \emph{missing}, never wrong. A returned pixel is \emph{correct} if $|d_\text{raw}-d_\text{GT}| \le \tau$ and \emph{confidently wrong} otherwise, with $\tau$ equal to 5\% of $d_\text{GT}$ (main) or 1~cm (secondary). We report pooled shares, \emph{wrong among returned} (WaR) $=\text{wrong}/(\text{correct}+\text{wrong})$, the \emph{too-far share} of wrong pixels with $d_\text{raw}>d_\text{GT}$, and the median and 90th percentile of $d_\text{raw}-d_\text{GT}$ over wrong pixels. WaR is the quantity a downstream planner experiences: of the depth it is given on glass, how much is false.

\textbf{Why not RMSE.} An average error mixes holes, which a planner can see, with wrong values, which it cannot, and a model that fills holes can lower an average error while adding wrong depth (Sec.~\ref{sec:models}). The buckets keep the two apart.

\textbf{Checks.} We erode the mask by 3 and 5 pixels to exclude boundary effects, fit a per-image plane-and-scale bias on non-mask pixels (ClearGrasp only), and keep ClearGrasp D435 test and validation separate because they differ strongly.

%% file: sections/failures.tex
\section{How Depth Cameras Fail on Glass}
\label{sec:failures}

\begin{figure}[t]
\centering
\includegraphics[width=\columnwidth]{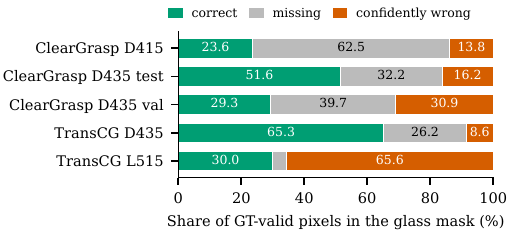}
\caption{Raw sensor depth inside the transparent-object mask at a 5\% tolerance, pooled over GT-valid pixels. Every group has a confidently wrong share; the L515 almost never returns nothing and is mostly wrong. Numbers in Table~\ref{tab:buckets}.}
\label{fig:buckets}
\end{figure}

\begin{table}[t]
\centering
\caption{Raw depth on the transparent-object mask (\%, 5\% tolerance, pooled). WaR: wrong among returned. Too far: share of wrong pixels reading farther than ground truth. Err.: median / 90th percentile of $d_\text{raw}-d_\text{GT}$ over wrong pixels.}
\label{tab:buckets}
\footnotesize
\setlength{\tabcolsep}{2.6pt}
\resizebox{\columnwidth}{!}{\input{generated/tab_buckets.tex}}
\end{table}

\textbf{The failure is common and has a direction.} Every group has a confidently wrong share (Fig.~\ref{fig:buckets}, Table~\ref{tab:buckets}), and in every group at least \FarMin of wrong pixels read too far, a few centimetres beyond the true surface. This is consistent with the sensor measuring the surface behind the glass, which is what optics would suggest; we have not tested the mechanism per sensor. The direction is not new; its rate per sensor, and how it splits between missing and wrong, is what the buckets show. Because the error has a sign, a filter can look for it (Sec.~\ref{sec:detect}).

\begin{figure*}[t]
\centering
\includegraphics[width=0.92\textwidth]{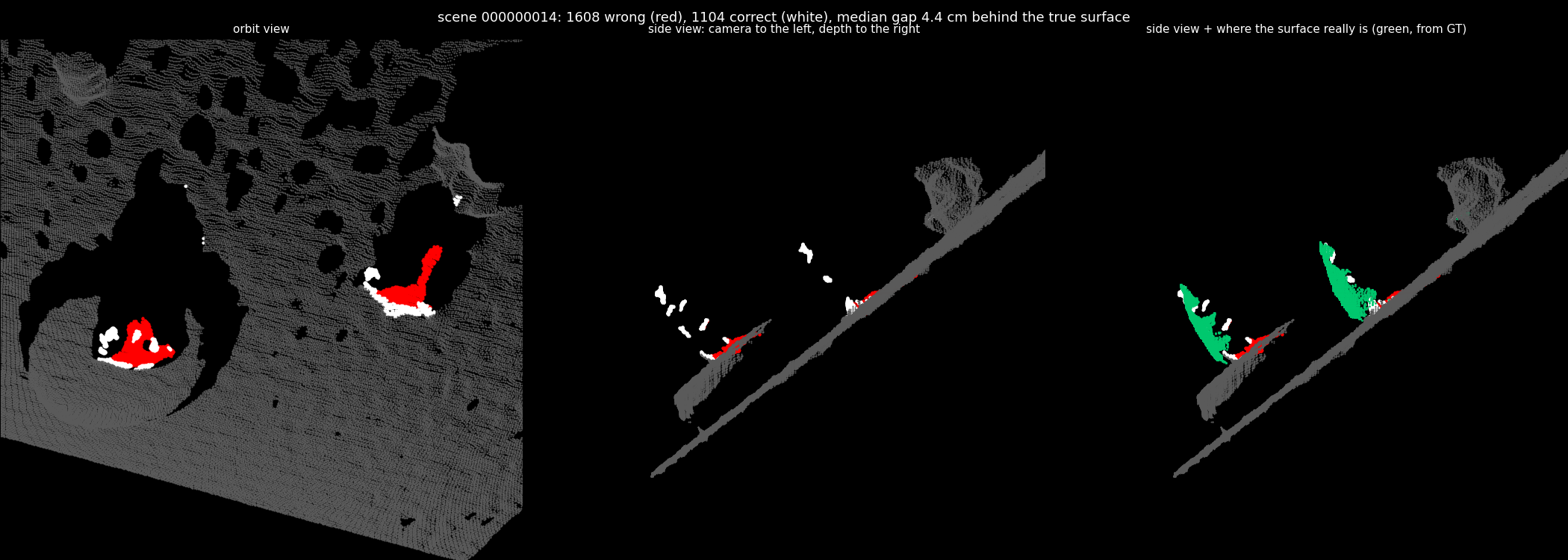}
\caption{ClearGrasp D435 test scene 14 (Apache-2.0). Left: raw point cloud; red points are confidently wrong glass pixels, white are correct. Middle: side view, camera on the left. Right: the same with the true glass surface in green, from ground truth. The wrong points lie on the table behind the glass. The scene ranks second of \nRankScenes D435 test scenes by a rule fixed before rendering (number of wrong pixels times their median depth gap), not by filter performance.}
\label{fig:gt}
\end{figure*}

\textbf{Sensors fail differently.} The stereo cameras more often return nothing than a wrong value: on ClearGrasp D415, \MissingCGDfourOneFive of glass pixels are missing. That is at least visible to a planner. The L515 almost always returns a value (\MissingTCGL missing) and \WaRTCGL of what it returns is wrong, by a median of \ErrMedTCGL~cm. A planner using the L515 receives a dense, plausible and mostly false surface. The L515 is a scanning time-of-flight camera and the D415 and D435 are active stereo cameras, so these numbers describe how each sensing principle fails on glass; they are not a ranking of the sensors. Fig.~\ref{fig:gt} shows one ClearGrasp D435 scene from the side: the wrong points lie on the table plane, while the true glass surface stands above it.

\textbf{Controls and robustness.} On the opaque part of ClearGrasp images raw depth is \CtrlCorrectMin to \CtrlCorrectMax correct with at most \CtrlWrongMax wrong at 5\%, so the glass error is not generic sensor noise. At the 1~cm tolerance, however, ClearGrasp D435 validation shows \CtrlValWrongOnecm wrong on opaque pixels, from a raw-to-ground-truth mismatch in a minority of images that a plane-and-scale fit does not remove (Sec.~\ref{sec:limitations}). Eroding the mask by 3 or 5 pixels changes the wrong share by at most \ErodeMaxChangeFive, and the fitted per-image bias is small, so neither boundary pixels nor a smooth depth offset explain the errors.

\textbf{What it would mean for an object.} As an illustration only (not a grasp experiment), we split each mask into connected components of at least 200 pixels (touching objects merge) and take each component's median raw error over its returned pixels. On the L515, of the \nObjLRet components with at least 20 returned pixels, \ObjLTwo would be placed more than 2~cm off and \ObjLFive more than 5~cm off, the latter all too far. On TransCG D435 the same proxy gives only \ObjDTwo beyond 2~cm, because a per-object median hides a minority of wrong pixels.

%% file: generated/tab_buckets.tex
\begin{tabular}{@{}lrrrrrrr@{}}
\toprule
Group & $n$ & Corr.\,$\uparrow$ & Miss. & Wrong\,$\downarrow$ & WaR\,$\downarrow$ & Too far & Err.\ cm \\
\midrule
ClearGrasp D415 & 90 & 23.6 & 62.5 & 13.8 & 36.9 & 100.0 & 5.2 / 8.7 \\
ClearGrasp D435 test & 23 & 51.6 & 32.2 & 16.2 & 23.9 & 100.0 & 3.9 / 5.6 \\
ClearGrasp D435 val & 173 & 29.3 & 39.7 & 30.9 & 51.3 & 99.8 & 6.2 / 10.8 \\
TransCG D435 & 2{,}175 & 65.3 & 26.2 & 8.6 & 11.6 & 100.0 & 3.5 / 5.9 \\
TransCG L515 & 2{,}049 & 30.0 & 4.4 & 65.6 & 68.6 & 100.0 & 5.8 / 10.0 \\
\bottomrule
\end{tabular}

%% file: sections/models.tex
\section{Do Learned Models Remove It?}
\label{sec:models}

\textbf{Setup.} We run Depth Anything~V2 Small~\cite{yang2024dav2} (RGB only) and the released TransCG DFNet checkpoint~\cite{fang2022transcg} (RGB and raw depth) on all ClearGrasp real images and on 300 random views per TransCG camera (seed 0). The monocular model's relative output is aligned per image by a scale and shift fitted outside the mask, so its score inside the mask is out of sample but optimistic, since the fit uses ground truth. TransCG rows use only DFNet's test scenes (5, 7 and 8; \nImgTCGDtestModels D435 and \nImgTCGLtestModels L515 views); ClearGrasp is cross-dataset for DFNet. We also track where each raw pixel ends up: a raw-wrong pixel can be fixed or inherited, a raw-missing pixel filled correctly or wrongly.

\begin{table}[t]
\centering
\caption{Raw sensor against two models on the transparent-object mask (\%, 5\% tolerance). $^\dagger$DFNet test scenes only. DA\,V2 is aligned per image using pixels outside the mask, which makes it an optimistic bound.}
\label{tab:models}
\footnotesize
\setlength{\tabcolsep}{3pt}
\input{generated/tab_models.tex}
\end{table}

\textbf{In domain it works, out of domain it hurts.} On its own TransCG D435 test scenes DFNet cuts the confidently wrong share from \DFNetTCGDRaw to \DFNetTCGD (Table~\ref{tab:models}). On ClearGrasp D415, a different dataset and a different RealSense model, it fills every missing pixel, and the wrong share rises from \DFNetDfourOneFiveRaw to \DFNetDfourOneFive. Of the missing ClearGrasp pixels DFNet fills, \DFNetFillWrongMin to \DFNetFillWrongMax become wrong: completion turns a visible hole into a silent error. On the L515 test scenes DFNet inherits \DFNetInheritL of the raw-wrong pixels. The shift from TransCG to ClearGrasp changes the scenes, objects, distances and ground-truth method together, and DFNet's own preprocessing (input resized to 320$\times$240, depth outside 0.3 to 1.0~m discarded, while ClearGrasp D435 depth reaches about 1.15~m) also differs from its training conditions, so we cannot say which of these causes the drop. We also did not verify the checkpoint's exact training split beyond the repository's documented one.

\textbf{A monocular model has its own floor.} Even with per-image alignment, Depth Anything~V2 is wrong on \DAVDfourOneFive of ClearGrasp D415 glass pixels. Its error on opaque pixels is also substantial, so a glass-specific excess can only be claimed where the mask error clearly exceeds that floor. Without alignment its metric scale is off at tabletop range and nearly every mask pixel is wrong.

%% file: generated/tab_models.tex
\begin{tabular}{@{}llrrrr@{}}
\toprule
Group & Depth source & Corr.\,$\uparrow$ & Miss. & Wrong\,$\downarrow$ & Too far \\
\midrule
ClearGrasp D415 & raw sensor & 23.6 & 62.5 & 13.8 & 100.0 \\
 & DA\,V2 (aligned) & 51.2 & 0.0 & 48.8 & 98.8 \\
 & DFNet & 61.0 & 0.0 & 39.0 & 72.4 \\
\addlinespace
ClearGrasp D435 test & raw sensor & 51.6 & 32.2 & 16.2 & 100.0 \\
 & DA\,V2 (aligned) & 72.9 & 0.0 & 27.1 & 81.0 \\
 & DFNet & 68.3 & 0.0 & 31.7 & 23.5 \\
\addlinespace
ClearGrasp D435 val & raw sensor & 29.3 & 39.7 & 30.9 & 99.8 \\
 & DA\,V2 (aligned) & 63.9 & 0.0 & 36.1 & 84.3 \\
 & DFNet & 46.5 & 0.0 & 53.5 & 85.3 \\
\addlinespace
TransCG D435$^\dagger$ & raw sensor & 56.7 & 30.0 & 13.2 & 100.0 \\
 & DA\,V2 (aligned) & 54.3 & 0.0 & 45.7 & 34.8 \\
 & DFNet & 93.8 & 0.0 & 6.2 & 62.1 \\
\addlinespace
TransCG L515$^\dagger$ & raw sensor & 37.3 & 1.6 & 61.1 & 100.0 \\
 & DA\,V2 (aligned) & 38.1 & 0.0 & 61.9 & 93.3 \\
 & DFNet & 50.9 & 0.0 & 49.1 & 97.3 \\
\bottomrule
\end{tabular}

%% file: sections/simulation.tex
\section{Can Simulation Reproduce It?}
\label{sec:sim}

\textbf{Simulator.} Scenes are rendered in Blender (Cycles): a textured table, one to five transparent objects from the nine ClearGrasp models dropped with rigid-body physics, opaque distractors, and random lights and camera poses. Each scene is rendered a second time with the transparent objects made opaque, which gives ground truth, as in ClearGrasp. \emph{Stereo:} left and right IR cameras and a dot-pattern projector whose pattern is refracted by the glass, with depth from OpenCV StereoSGBM~\cite{hirschmuller2008sgm}; baselines follow Intel's datasheet~\cite{realsense2026d400}. Matcher settings were tuned on opaque twins only. \emph{ToF:} an approximation in which depth is an amplitude-weighted mix of the glass front surface and the first opaque surface behind it, with Fresnel reflectance setting the weights.

\textbf{The glass causes the failure, and the direction is reproduced.} The same stereo pipeline is \SimTwinCorrectDfour and \SimTwinCorrectDthree correct on the opaque twins (D415-like and D435-like) but only \SimGlassCorrectDfour and \SimGlassCorrectDthree with glass, and at least \SimFarMin of simulated wrong pixels read too far, as in the real data. Uncalibrated rates are off: simulated stereo returns confident values where the real cameras leave holes.

\textbf{Calibration.} We fit at most three parameters per sensor by grid search on separate real data, under a protocol committed before tuning: stereo confidence thresholds on ClearGrasp D435 validation, and ToF glass-return gain, transmission and minimum-return threshold on TransCG L515 training scenes. The loss is the sum of absolute differences of the correct, missing and wrong shares in percentage points. Settings had to keep at least 98\% correct on opaque twins, which left the stereo fit with one effective parameter and the ToF fit with two. Frozen parameters were applied to freshly rendered scenes and compared with held-out real sets (Table~\ref{tab:calib}).

\begin{table}[t]
\centering
\caption{Held-out comparison on the transparent-object mask (\%, 5\%). Loss: sum of absolute differences of the three shares to the real set (percentage points). $^\dagger$TransCG test scenes 5, 7, 8. Held-out real sets had been seen in earlier analysis (not blind).}
\label{tab:calib}
\footnotesize
\setlength{\tabcolsep}{2.8pt}
\input{generated/tab_calib.tex}
\end{table}

Calibration lowers the held-out loss on all three sets: \CalLossUncalDthree to \CalLossCalDthree (D435), \CalLossUncalDfour to \CalLossCalDfour (D415) and \CalLossUncalL to \CalLossCalL (L515). For ToF the simulated shares come close to the real ones. For stereo the gain comes mostly from moving wrong pixels into ``missing''; wrong among returned stays at \CalWaRCalDthree and \CalWaRCalDfour against \CalWaRRealDthree and \CalWaRRealDfour real, so simulated stereo is still too often confidently wrong. The held-out real sets had been seen in earlier phases of this work, so this is not a blind test; the protocol only ensures the search never read them, and the fresh simulated sets are small (20 to 40 scenes).

%% file: generated/tab_calib.tex
\begin{tabular}{@{}llrrrrr@{}}
\toprule
Held-out set & Source & Corr. & Miss. & Wrong & WaR & Loss\,$\downarrow$ \\
\midrule
ClearGrasp D435 test & real & 51.6 & 32.2 & 16.2 & 23.9 &  \\
 & sim, uncal. & 33.1 & 6.2 & 60.7 & 64.7 & 88.9 \\
 & sim, calibrated & 25.4 & 31.0 & 43.6 & 63.2 & 54.8 \\
\addlinespace
ClearGrasp D415 & real & 23.6 & 62.5 & 13.8 & 36.9 &  \\
 & sim, uncal. & 30.7 & 13.9 & 55.4 & 64.3 & 97.2 \\
 & sim, calibrated & 20.9 & 46.1 & 33.0 & 61.2 & 38.4 \\
\addlinespace
TransCG L515$^\dagger$ & real & 38.0 & 1.8 & 60.3 & 61.4 &  \\
 & sim, uncal. & 17.3 & 0.8 & 81.9 & 82.6 & 43.3 \\
 & sim, calibrated & 35.2 & 0.8 & 64.0 & 64.5 & 7.4 \\
\bottomrule
\end{tabular}

%% file: sections/detect.tex
\section{Can a Robot Flag It at Run Time?}
\label{sec:detect}

\subsection{The failures are largely locatable from RGB}
\label{sec:rgbmask}
We ran the ClearGrasp mask network (RGB only, trained on synthetic images; its training configuration evaluates on real D435 validation every epoch, so the released checkpoint may have been selected there)~\cite{sajjan2020cleargrasp} on the ClearGrasp real images and asked how many of the sensor's confidently wrong pixels fall inside the predicted mask. At 5\% it covers \FlagRecallMin to \FlagRecallMax of them while flagging \FlagCorrMin to \FlagCorrMax of correct pixels. Much of this recall comes from over-coverage: the predicted mask is \FlagAreaMin to \FlagAreaMax times the ground-truth area, its IoU is \FlagIoUMin to \FlagIoUMax, and only \FlagPrecMin to \FlagPrecMax of the flagged returned pixels are actually wrong. We conclude that the failure is largely \emph{locatable} from RGB, not that this network is a usable detector.

\subsection{A depth-only filter (v0.1)}
\textbf{Idea.} Because wrong pixels read too far (Sec.~\ref{sec:failures}), a glass region often appears as a pit in the depth image: a patch that is farther than the ring of returned pixels around it. We treat elevation as $-d$ and fill pits with Priority-Flood~\cite{barnes2014priorityflood}.

\begin{algorithm}[t]
\caption{v0.1 depth-only flagging (per frame)}
\label{alg:v01}
\begin{algorithmic}[1]
\State $E \gets -d$ on a grid downsampled by $s$; pixels that are missing or beyond $d_\text{max}$ are impassable
\State $F \gets$ Priority-Flood fill of $E$ from the image border inwards
\State $b \gets F - E$ \Comment{pit depth per pixel}
\State Flag pixels with $b > \max(\delta_\text{abs}, \delta_\text{rel}\, d)$
\State Keep connected regions with area $\ge a_\text{min}$ that do not touch the image border
\State Score each region from its mean pit depth and the share of its perimeter next to missing pixels; keep it if the score $\ge c$
\State Keep a region only if a fraction $\ge \phi$ of its boundary is returned depth nearer than the region (holes alone never flag)
\State Publish depth with flagged pixels set invalid, the mask, a cloud at the median depth of those nearer boundary pixels, and diagnostics
\end{algorithmic}
\end{algorithm}

\textbf{Implementation.} The filter is a composable ROS~2 node in C++ (continuous integration builds it for Jazzy and Humble; evaluation used Jazzy in a container) with a standalone command-line build used for all evaluation. The D435 profile uses $s=3$, $a_\text{min}=\MinArea$ pixels, $c=\ConfThresh$, $\phi=\MinNearerFrac$ and $d_\text{max}=\MaxRange$~m. It publishes filtered depth, the flag mask, a \texttt{suspected\_obstacles} point cloud and standard diagnostics, reusing the input header. Dropping pixels alone is not enough for navigation: in a standard Nav2~\cite{macenski2020nav2} costmap setup, invalid pixels are dropped from the observation, so glass would become unknown space, not an obstacle; the cloud is meant to mark it, with clearing disabled for that source.

\textbf{Protocol.} All parameters were selected on ClearGrasp D435 validation only, by a rule fixed before any test run: maximise wrong pixels removed subject to at most 5\% of correct glass pixels lost (pooled, 5\% tolerance), over \nTuneConfigs configurations. The rule selected $\delta_\text{abs}=\SelMinDepthCm$~cm and $\delta_\text{rel}=\SelMinRel$ with boundary verification. D435 test and D415 test were then run exactly once. We report wrong removed (share of raw-wrong mask pixels flagged), correct lost (share of raw-correct mask pixels flagged) and outside-mask flagged (share of returned non-mask pixels flagged, i.e.\ false alarms on opaque surfaces).

\begin{table}[t]
\centering
\caption{Filters on ClearGrasp real images (\%, 5\% tolerance, pooled). $^*$D435 val is the tuning set for every row. The untuned RGB setting was declared before the test runs, but preferring it is a test-informed choice (Sec.~\ref{sec:rgbprop}).}
\label{tab:filter}
\footnotesize
\setlength{\tabcolsep}{4pt}
\input{generated/tab_filter.tex}
\end{table}

\textbf{Results.} v0.1 removes \VWrongRemovedTestDthree of wrong pixels on D435 test (95\% image-bootstrap interval \VWrongRemovedTestDthreeLo to \VWrongRemovedTestDthreeHi; only \nImgCGDtest images) and \VWrongRemovedTestDfour on D415 test (\VWrongRemovedTestDfourLo to \VWrongRemovedTestDfourHi) (Table~\ref{tab:filter}); wrong among returned falls only from \VWaRBeforeTestDthree to \VWaRAfterTestDthree on D435 test. The 5\% budget did not transfer: D435 test loses \VCorrectLostTestDthree of correct pixels. It also flags \VOutsideTestDthree of returned non-mask pixels on both test sets: regions that also look like pits, for example on a dark case and a far wall in our demo scenes. The core filter takes \LatMean~ms per $1280{\times}720$ frame on average (95th percentile \LatPNineFive~ms; downsample 3, two-CPU arm64 container, core only) and \LatSmall~ms at $640{\times}480$ (downsample 2).

\textbf{Why depth alone stops here.} The method needs glass to be enclosed by nearer returned depth, but \CGMissingMin to \CGMissingMax of ClearGrasp glass pixels are missing, so glass is often bordered by holes. With the default thresholds (\DefMinDepthCm~cm, \DefMinRel), letting holes take the elevation of their neighbours makes the fill drain through them, and almost nothing is enclosed: this variant removes only \AblBFS on validation. Making holes impassable raises it to \AblSkip. Threshold tuning then gives \TuneBestNoVerify without boundary verification and \TuneBestVerify with it, a near tie; the rule picked the latter. On TransCG, where fewer glass pixels are missing (\HRawMissing), v0.1 removes more (\HVWrongRemoved, Sec.~\ref{sec:rgbprop}), which is consistent with this explanation but does not prove it.

\textbf{The obstacle cloud is not yet protective.} In a headless Nav2 costmap test on our tabletop demo scenes, the cloud was placed at the depth of the surface around the glass, here the table, so it added no obstacle cells over the glass, while false flags added phantom cells. We therefore call the cloud experimental.

\subsection{An RGB-proposed variant, and a pre-registered failure}
\label{sec:rgbprop}
\textbf{Method.} The RGB mask proposes regions and depth verifies them: for each connected region of the predicted mask we take the median depth of a ring of returned pixels just outside it, and flag pixels inside that read farther than the ring median by more than the same thresholds.

\begin{figure}[t]
\centering
\includegraphics[width=\columnwidth]{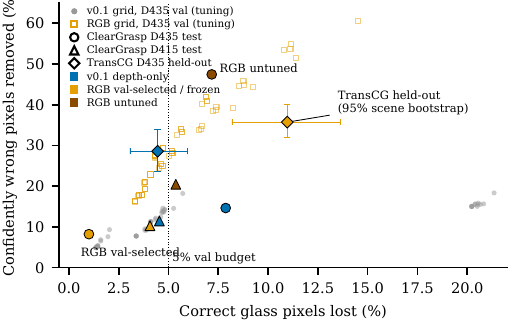}
\caption{Wrong pixels removed against correct pixels lost. Grey and hollow orange: every configuration tried on D435 validation. Filled markers: test runs. Diamonds: the pre-registered TransCG held-out run with 95\% scene-bootstrap intervals. The selected RGB setting fell below v0.1 on test; on held-out data the frozen RGB setting removed more than v0.1 but lost more than twice as many correct pixels.}
\label{fig:tradeoff}
\end{figure}

\textbf{Selection overfit.} A rule fixed before any test run selected a 5-pixel ring and a 3~cm threshold on D435 validation, over \nRGBTuneConfigs configurations; we also declared, before running, that the untuned setting (15-pixel ring, v0.1 thresholds) would be reported alongside. The selected setting overfit: it removed \RWrongRemovedSelVal on validation but only \RWrongRemovedSelTestDthree and \RWrongRemovedSelTestDfour on the two test sets, less than v0.1 (Table~\ref{tab:filter}, Fig.~\ref{fig:tradeoff}). The untuned setting kept its wrong-pixel removal on test (\RWrongRemovedUntTestDthree and \RWrongRemovedUntTestDfour) with near-zero outside-mask flags, but it loses \RCorrectLostUntVal of correct pixels on validation and \RCorrectLostUntTestDthree on D435 test, above the 5\% budget. Preferring it after seeing these numbers is a test-informed choice, so the ClearGrasp test sets could no longer confirm anything.

\textbf{Pre-registered held-out test.} We therefore froze the untuned setting, the code (by hash) and a decision rule, and only then ran both methods once on all \HScenes scenes of the official TransCG D435 test split (\HViews views), on which neither method had been tuned or run (GlassBench had earlier measured raw-depth statistics, with no filter, on three of these scenes). The split holds out a subset of objects that appear only in test scenes, but it is not strictly object-disjoint: some objects in test scenes also appear in training scenes, so this is a held-out-scene test rather than a test on entirely unseen objects. Rule: PASS only if (1)~the RGB variant removes at least $1.5\times$ as many wrong pixels as v0.1, with the lower bound of the 95\% scene-bootstrap interval of that ratio also at least $1.5$; (2)~it loses at most 2 percentage points more correct pixels than v0.1; and (3)~it flags fewer outside-mask pixels.

\begin{table}[t]
\centering
\caption{Pre-registered held-out run on the TransCG D435 test split (\HScenes scenes, \HViews views; \%, 5\% tolerance, pooled). Brackets: 95\% bootstrap over scenes. Verdict: \HVerdict. Evaluated on TransCG~\cite{fang2022transcg}, CC BY-NC-SA 4.0; pooled numbers only.}
\label{tab:heldout}
\footnotesize
\setlength{\tabcolsep}{2.5pt}
\resizebox{\columnwidth}{!}{\input{generated/tab_heldout.tex}}
\end{table}

\textbf{Result: FAIL.} The RGB variant removed \HRWrongRemoved of wrong pixels against \HVWrongRemoved for v0.1, a ratio of \HRatio (95\% interval \HRatioLo to \HRatioHi), below the bar (Table~\ref{tab:heldout}). It lost \HRCorrectLost of correct pixels against \HVCorrectLost, above the guardrail of \HGuard. Only condition (3) held. The RGB mode therefore stays off by default, and the TransCG test split is now closed to further tuning. The proposal masks had an IoU of \HIoU with the ground-truth masks and contained only \HInside of the wrong pixels, so mask quality limits what the method can reach on TransCG. Mask quality is not the whole story, though: on ClearGrasp validation the method with ground-truth masks removed \RWrongRemovedGTVal of wrong pixels, no more than with predicted masks (\RWrongRemovedUntVal). We have not resolved this.

\textbf{What this means.} Locating glass from RGB (Sec.~\ref{sec:rgbmask}) is not the same as flagging the wrong pixels on unseen scenes. The gap between ``covers most wrong pixels on ClearGrasp'' and ``fails a fair held-out test'' is itself a generalisation gap, the same pattern we saw for DFNet in Sec.~\ref{sec:models}.

%% file: generated/tab_filter.tex
\begin{tabular}{@{}lrrr@{}}
\toprule
Method & D435 val$^*$ & D435 test & D415 test \\
\midrule
\multicolumn{4}{@{}l}{\emph{Wrong removed (\%) $\uparrow$}}\\
\quad v0.1 depth-only & 14.6 & 14.6 & 11.4 \\
\quad RGB, val-selected & 29.3 & 8.2 & 10.3 \\
\quad RGB, untuned & 44.5 & 47.4 & 20.4 \\
\addlinespace
\multicolumn{4}{@{}l}{\emph{Correct lost (\%) $\downarrow$}}\\
\quad v0.1 depth-only & 4.7 & 7.9 & 4.5 \\
\quad RGB, val-selected & 4.7 & 1.0 & 4.1 \\
\quad RGB, untuned & 8.6 & 7.2 & 5.4 \\
\addlinespace
\multicolumn{4}{@{}l}{\emph{Outside-mask returned pixels flagged (\%) $\downarrow$}}\\
\quad v0.1 depth-only & 6.0 & 8.7 & 8.7 \\
\quad RGB, val-selected & 0.2 & 0.2 & 0.2 \\
\quad RGB, untuned & 0.3 & 0.4 & 0.4 \\
\bottomrule
\end{tabular}

%% file: generated/tab_heldout.tex
\begin{tabular}{@{}lccc@{}}
\toprule
Method & Wrong removed\,$\uparrow$ & Correct lost\,$\downarrow$ & Outside flagged\,$\downarrow$ \\
\midrule
v0.1 depth-only & 28.6 [23.6, 33.9] & 4.5 [3.1, 6.0] & 2.4 [1.9, 2.9] \\
RGB proposal (frozen) & 35.7 [31.9, 40.0] & 11.0 [8.2, 13.6] & 2.2 [1.7, 2.6] \\
\midrule
Ratio RGB / v0.1 & 1.25 [1.06, 1.48] & & \\
\bottomrule
\end{tabular}

%% file: sections/limitations.tex
\section{Limitations}
\label{sec:limitations}

\begin{itemize}
\item \textbf{No new data capture.} All real data is public. We captured nothing ourselves, so we cannot vary objects, distances or lighting.
\item \textbf{Intel sensors only.} All three cameras are RealSense (D415, D435, L515). Other stereo and ToF cameras, and stereo foundation models, are untested.
\item \textbf{Tabletop objects only.} No doors, windows, partitions or shelves. Vertical glass is the case most relevant to navigation and is untested.
\item \textbf{No robot experiment.} We ran no grasp or navigation trial. The per-object proxy uses grasp tolerances as an illustrative assumption only. The obstacle cloud did not protect the glass in our costmap test.
\item \textbf{Ground truth.} TransCG ground truth is rendered from meshes and poses and has no independent opaque control; some wrong pixels near mask edges may be ground-truth error, although erosion leaves the TransCG shares nearly unchanged. ClearGrasp D435 validation, our tuning set, has a raw-to-ground-truth mismatch on opaque pixels in a minority of images (\CtrlValWrongOnecm wrong at 1~cm).
\item \textbf{Coverage.} Our TransCG measurement uses scenes 1 to 10 of 130; the model comparison uses 300 sampled views per camera; ClearGrasp D435 test has only \nImgCGDtest images.
\item \textbf{Models.} The monocular model is scored after an alignment that uses ground truth, so it says little about deployable monocular depth. DFNet's preprocessing differs from ClearGrasp conditions (Sec.~\ref{sec:models}); separating that from the dataset shift needs new runs.
\item \textbf{Simulation.} The ToF model is a simple mix without multipath; after calibration its error size is smaller than real (median / 90th percentile \CalErrMedLCal / \CalErrPLCal~cm against \CalErrMedLReal / \CalErrPLReal~cm). Stereo parameters fitted on D435-like scenes were applied to D415-like scenes, and the D415-like field of view (69.4$^\circ$, the colour camera's) differs from the datasheet's 65$^\circ$ for depth; a paired re-render changed the shares by at most 2.4 points. Held-out real sets were not blind; simulated held-out sets are small.
\item \textbf{Uncertainty.} Apart from the held-out run and the v0.1 test results, we report point estimates; ClearGrasp D435 test has \nImgCGDtest images and its intervals are wide.
\item \textbf{Filters.} v0.1 was tuned on one camera and one dataset; its validation budget did not hold on test. The RGB variant depends on a mask network trained only on synthetic images. Latency is for the core filter in a container, not end-to-end node latency on a robot computer.
\item \textbf{Not a safety system.} The filter reduces silent depth failures on the data we measured. It does not certify that a robot will avoid glass.
\end{itemize}

%% file: sections/conclusion.tex
\section{Conclusion}
\label{sec:conclusion}

On transparent objects, commodity depth cameras do not just miss: they return confident distances to the surface behind the glass, almost always too far. Separating missing from confidently wrong depth makes this visible, shows that a learned repair model can hide holes by adding wrong depth, and shows that a simulator can reproduce the direction of the error before it reproduces its rate. A depth-only filter can exploit that direction in real time but stops where glass is bordered by holes, and a promising RGB-proposed variant did not survive a fair held-out test. We release the benchmark, the filter, every result file and the failed protocol so that others can do better against the same bar.

\section*{Acknowledgments}
We thank the authors of ClearGrasp and TransCG for releasing their data. ClearGrasp data and models are used under Apache-2.0. TransCG data is used under CC BY-NC-SA 4.0 for non-commercial research; we redistribute none of it and report only pooled numbers. Claude (Anthropic) was used to help draft text and write analysis code. Every number in this paper is generated from the released result files, and the author checked every claim.

%% file: sections/appendix.tex
\section{Reproducibility}
\label{app:repro}
Every result number in this paper is a macro generated from the released CSV files by \texttt{scripts/make\_numbers.py}; tables and figures are generated by the same scripts. GlassBench (\url{https://github.com/limit-case/glassbench}): \texttt{tools/evaluation/three\_bucket.py} (Sec.~\ref{sec:failures}), \texttt{tools/evaluation/models\_eval.py} (Sec.~\ref{sec:models}), \texttt{tools/flagging/flag\_eval.py} (Sec.~\ref{sec:rgbmask}), \texttt{tools/simulation/} and \texttt{tools/calibration/} (Sec.~\ref{sec:sim}); outputs in \texttt{data/}. limit\_case\_ros2 (\url{https://github.com/limit-case/ros2}): \texttt{scripts/tune\_val.py}, \texttt{scripts/eval\_glassbench.py}, \texttt{scripts/eval\_rgb\_proposal.py} and \texttt{scripts/eval\_transcg.py}; outputs in \texttt{results/}; decisions, with dates, in the repository's decision log. Data must be downloaded separately from the ClearGrasp and TransCG project pages.
All numbers were generated from GlassBench commit \texttt{daee5c7} (\texttt{daee5c7bba727c9c70725ace96aa9cb304bf64a8}) and limit\_case\_ros2 commit \texttt{6b8bf32} (\texttt{6b8bf3283eaacfff5ea702b9480a560cae9ba914}, release v0.1.0).

\section{Pre-registered held-out protocol}
\label{app:protocol}
Frozen before the run (repository file \texttt{docs/v0.2\_protocol.md}): method \texttt{ring\_flag} with a 15-pixel ring, thresholds 1~cm and 1.5\%, at least 20 ring pixels; the ClearGrasp mask checkpoint identified by its SHA-256 hash; v0.1 with the D435 profile as baseline on the same images; all D435 views with ground truth in the \HScenes official test scenes, no subsampling; 2000 bootstrap resamples over scenes with a fixed seed; the three-part PASS rule of Sec.~\ref{sec:rgbprop}; no tuning, subset selection or rerun after results. The script printed no metric until all scenes were done and refused to continue if the code hashes changed between scenes. The run took place once; the verdict was \HVerdict.